\documentclass[11pt,letterpaper]{article}

\usepackage[T1]{fontenc}
\usepackage[utf8]{inputenc}
\usepackage{lmodern}
\usepackage{microtype}
\usepackage[margin=1in]{geometry}
\usepackage{amsmath,amssymb}
\usepackage{booktabs,tabularx,array}
\usepackage{xcolor}
\usepackage{tikz}
\usepackage{pgfplots}
\usepackage{float}
\usepackage{caption}
\usepackage{enumitem}
\usepackage[hidelinks,colorlinks=true,citecolor=aimsNavy,linkcolor=aimsNavy,urlcolor=aimsTeal]{hyperref}

\pgfplotsset{compat=1.18}
\usetikzlibrary{positioning,arrows.meta,fit,backgrounds,shapes.geometric}
\newcolumntype{L}[1]{>{\raggedright\arraybackslash}p{#1}}

\definecolor{aimsTeal}{HTML}{1F6E6C}
\definecolor{aimsTealLight}{HTML}{E6F2F0}
\definecolor{aimsNavy}{HTML}{23456B}
\definecolor{aimsNavyLight}{HTML}{EAF0F7}
\definecolor{aimsAmber}{HTML}{B85D19}
\definecolor{aimsAmberLight}{HTML}{FBF1E6}
\definecolor{aimsSlate}{HTML}{4A5568}
\definecolor{aimsGrayLight}{HTML}{F4F6F8}
\definecolor{aimsBorder}{HTML}{B8C4D0}
\definecolor{aimsRed}{HTML}{A63429}

\title{\vspace{-1.6em}\Large\bfseries AIMS-Matter: An AI Agent for First-Principles Calculations in Materials Science}

\author{
  Bin Shao\thanks{Corresponding author. Email: \texttt{bshao@nankai.edu.cn}}$^{\;1,2,3}$,
  Xinyue Zhang$^{1}$,
  Huan Li$^{1}$,
  Wenchuang Yuan$^{1}$,
  Peixuan Liu$^{1}$,\\
  Zhiyang Liu\thanks{Corresponding author. Email: \texttt{liuzhiyang@nankai.edu.cn}}$^{\;1,2,3}$,
  and Weichao Wang\thanks{Corresponding author. Email: \texttt{weichaowang@nankai.edu.cn}}$^{\;1,3,4,5}$\\[5pt]
  \footnotesize $^{1}$College of Electronic Information and Optical Engineering, Nankai University, Tianjin 300350, China\\[-1pt]
  \footnotesize $^{2}$Tianjin Key Laboratory of Optoelectronic Sensor and Sensing Network Technology,\\[-1pt]
  \footnotesize Nankai University, Tianjin 300350, China\\[-1pt]
  \footnotesize $^{3}$Shenzhen Research Institute of Nankai University, Shenzhen 518057, China\\[-1pt]
  \footnotesize $^{4}$College of Energy and Environment Science, Yunnan Normal University, Kunming 650500, China\\[-1pt]
  \footnotesize $^{5}$Southwest United Graduate School, Kunming 650092, China
}

\date{\vspace{-1.4em}}

\begin{document}
\maketitle

\begin{abstract}
We present \textbf{AIMS-Matter}, an AI agent that lets researchers use natural language to set up and run first-principles calculations. A large language model interprets user requests and plans workflows. AIMS-Matter then calls specialized tools to build atomic structures, prepare and check input files, manage cluster jobs, and analyze results. Researchers can use these tools individually or combine them in an end-to-end workflow. Currently, AIMS-Matter supports foundational electronic-structure calculations alongside three active research domains---\emph{catalysis}, \emph{defects}, and \emph{lattice dynamics}. We illustrate these workflows with three examples: band-structure calculations for bulk silicon, hydrogen adsorption on Pt(111), and calculations of silicon phonons and lattice thermal conductivity. AIMS-Matter automates routine setup, execution, and analysis while allowing researchers to specify the physical model and trace reported results back to the underlying calculations. By connecting reusable tools for first-principles calculations, AIMS-Matter aims to serve as computational infrastructure for materials research.

\end{abstract}

\section{Introduction}
\label{sec:intro}

AI agents are beginning to play an active role in scientific research, from planning and running chemistry experiments to coordinating atomistic simulations for alloy design~\cite{coscientist,chemcrow,atomagents}. Computational materials science is particularly well suited to this approach because many studies use the same sequence of operations across different structures or compositions~\cite{atomate2}. In a density functional theory (DFT) study of surface adsorption, for example, each candidate surface requires an atomic model, a set of calculations, and a consistent energy reference~\cite{greeley2006,norskov}. An agent can coordinate these steps across candidates and flag calculations that need review. Reducing the manual work between runs could help researchers compare more candidates and test follow-up hypotheses sooner.

Comparing candidate materials with first-principles calculations requires a consistent workflow and a suitable choice of atomic structure and input parameters for each system. Materials software libraries provide reusable routines for building structures and running calculations~\cite{pymatgen,atomate2,jobflow}. Recent studies show how agents can translate natural-language requests into first-principles workflows~\cite{vaspilot,solido,dreams,tritondft,autodft} or generate and run code to perform simulations and analyze results~\cite{vaspagent,matclaw}. We developed MASON to give agents reusable tools for building and modifying atomistic models~\cite{mason}. With INCARBench, we found that language models could correctly set many input parameters for the Vienna \emph{Ab initio} Simulation Package (VASP)~\cite{vasp1,vasp2} yet miss combinations needed for a particular task, especially in magnetic and DFT+$U$ calculations~\cite{incarbench}. We also developed INCAR-SLM for local generation of VASP INCAR files using a compact language model and rule-based post-processing~\cite{incarslm}.

Building on our work on structure preparation and input generation, we developed \textbf{AIMS-Matter}, an agent for first-principles calculations within AIMS (AI Infrastructure for Modern Science). With AIMS-Matter, researchers specify the scientific question and retain control over modeling choices such as surface termination, magnetic order, and the energy reference. A large language model interprets the request, identifies choices that need clarification, and plans the calculation. Through the Model Context Protocol (MCP), it calls specialized tools to build structures, prepare and check VASP inputs, manage cluster jobs, and extract results. Researchers can use these tools individually or as a complete workflow and inspect the inputs and outputs at each stage. We illustrate these uses by tracing the relaxed structure and charge density through a silicon band-structure calculation, combining total energies to obtain the hydrogen adsorption energy on Pt(111), and using silicon force data to compute harmonic phonons and check force-constant conversion for thermal transport.

\section{System Overview and Workflow}
\label{sec:arch}

\subsection{How the Agent Works}
\label{sec:boundary}

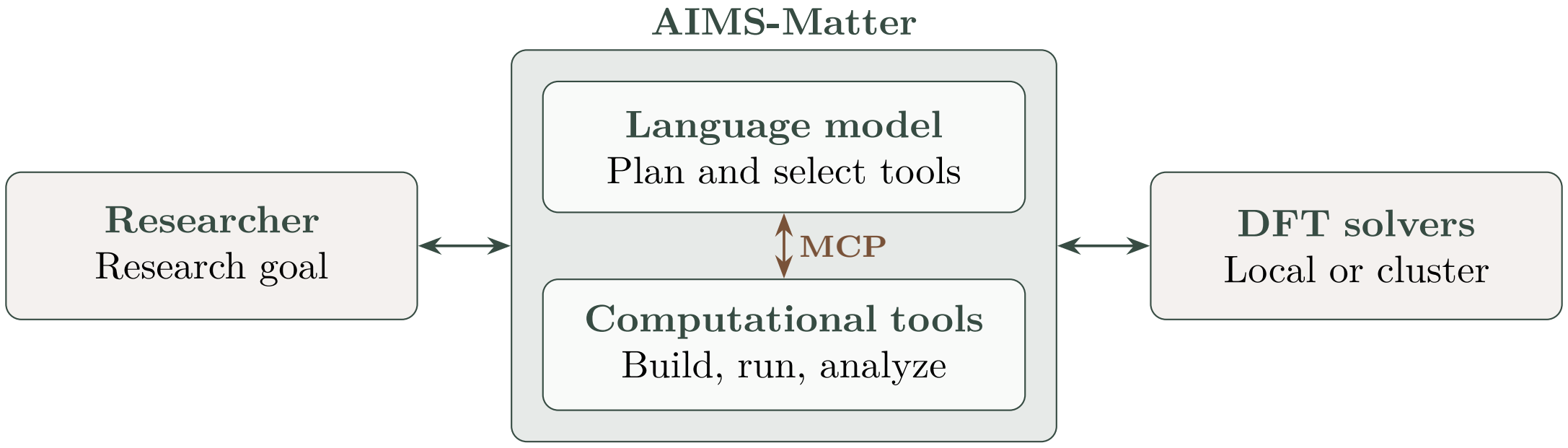
\begin{figure}[H]
\centering
\definecolor{archPine}{HTML}{374C43}
\definecolor{archUmber}{HTML}{795238}
\begin{tikzpicture}[
  box/.style={draw=archPine,rounded corners,align=center,inner sep=6pt,font=\small},
  innerbox/.style={box,fill=archPine!3!white,text width=4cm,minimum height=1.2cm},
  sidebox/.style={box,fill=archUmber!8!white,text width=3.35cm,minimum height=1.35cm},
  heading/.style={font=\small\bfseries,text=archPine},
  link/.style={{Stealth}-{Stealth},draw=archPine,line width=0.7pt}
]
\newcommand{\archtitle}[1]{\textcolor{archPine}{\textbf{#1}}}
\node[innerbox] (model) {\archtitle{Language model}\\Plan and select tools};
\node[innerbox,below=0.6cm of model] (tools) {\archtitle{Computational tools}\\Build, run, analyze};
\begin{scope}[on background layer]
\node[box,fill=archPine!12!white,fit=(model)(tools),inner sep=8pt,label={[heading]above:AIMS-Matter}] (agent) {};
\end{scope}
\node[sidebox,left=0.85cm of agent] (user) {\archtitle{Researcher}\\Research goal};
\node[sidebox,right=0.85cm of agent] (solver) {\archtitle{DFT solvers}\\Local or cluster};
\draw[link] (user.east)--(agent.west);
\draw[link,draw=archUmber] (model.south)--node[right,font=\scriptsize\bfseries,text=archUmber]{MCP}(tools.north);
\draw[link] (agent.east)--(solver.west);
\end{tikzpicture}
\caption{How AIMS-Matter works. The researcher provides the scientific question. Within the agent, the language model plans the workflow and invokes computational tools through MCP. The agent exchanges input files and raw outputs with local or cluster solvers through these tools, and uses the returned results to continue the workflow and report findings.}
\label{fig:arch}
\end{figure}

Figure~\ref{fig:arch} shows how AIMS-Matter translates a researcher's request into a calculation. The language model asks for clarification when a choice such as the surface termination or magnetic order is underspecified. It then plans the workflow and invokes computational tools through MCP. These tools prepare structures and input files, manage calculations on a local machine or cluster, and extract results from solver outputs. The model uses the returned results to determine the next step or report its findings to the researcher.

\subsection{Representative MCP Tools}
\label{sec:mcp-tools}

Table~\ref{tab:mcp-tools} lists representative tools. For a surface adsorption calculation, for example, \texttt{generate\_slab} builds the surface model and \texttt{add\_adsorbate} places the adsorbate at the specified site. Once the adsorbed system and its references have been calculated, \texttt{energetics} combines their total energies to obtain the adsorption energy.

\begin{table}[H]
\centering
\caption{Representative MCP tools in AIMS-Matter.}
\label{tab:mcp-tools}
\small
\begin{tabularx}{\linewidth}{@{}L{0.36\linewidth}>{\raggedright\arraybackslash}X@{}}
\toprule
Tool & Function \\
\midrule
\texttt{extract} & \textbf{Extract} text and tables from documents. \\
\texttt{search\_materials} & \textbf{Find} candidate crystal structures. \\
\texttt{generate\_slab} & \textbf{Build} a slab from a bulk crystal. \\
\texttt{make\_vacancy} & \textbf{Create} an atomic vacancy. \\
\texttt{add\_adsorbate} & \textbf{Place} an adsorbate on a surface. \\
\texttt{generate\_incar} & \textbf{Generate} VASP INCAR settings. \\
\texttt{verify\_inputs} & \textbf{Check} VASP input files. \\
\texttt{run\_local} & \textbf{Run} calculations locally. \\
\texttt{remote} & \textbf{Manage} cluster jobs. \\
\texttt{analyze\_outputs} & \textbf{Analyze} VASP results. \\
\texttt{energetics} & \textbf{Compute} adsorption, surface, and reaction energies. \\
\texttt{phonon} & \textbf{Calculate} harmonic phonon properties. \\
\bottomrule
\end{tabularx}
\end{table}

\section{Example Workflows}
\label{sec:demos}

\subsection{Electronic Structure of Silicon}
\label{sec:si_band}

AIMS-Matter ran three VASP calculations for bulk silicon using the PBE functional~\cite{pbe}. A geometry relaxation supplied the two-atom primitive cell for both subsequent stages. A self-consistent calculation on an $8\times8\times8$ mesh then supplied the charge density for a fixed-density band calculation along a path of 200 $k$-points. Comparison of the archived files confirmed that the later stages used the relaxed structure and that the band calculation used the charge density from the self-consistent run.

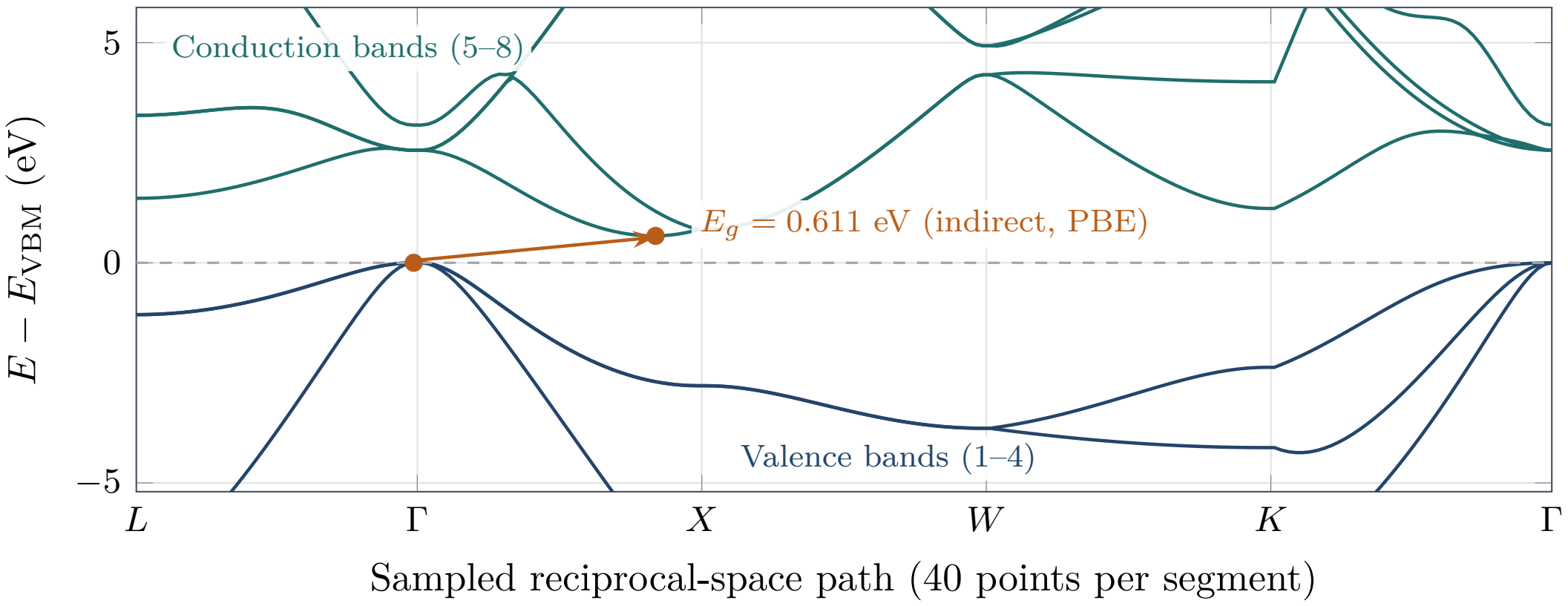
\begin{figure}[H]
\centering
\begin{tikzpicture}
\begin{axis}[
  width=0.86\linewidth,
  height=5.9cm,
  xmin=0, xmax=199,
  ymin=-5.2, ymax=5.8,
  xlabel={Sampled reciprocal-space path (40 points per segment)},
  ylabel={$E - E_{\mathrm{VBM}}$ (eV)},
  xtick={0, 39.5, 79.5, 119.5, 159.5, 199},
  xticklabels={$L$, $\Gamma$, $X$, $W$, $K$, $\Gamma$},
  xmajorgrids,
  ymajorgrids,
  grid style={gray!22},
  tick label style={font=\footnotesize},
  label style={font=\small},
  axis line style={aimsSlate}
]
  \pgfplotsinvokeforeach{1,2,3,4}{%
    \addplot[aimsNavy, line width=0.85pt, no marks] table[x=point, y expr=\thisrow{b#1}-5.612360]{data/si-bands.dat};
  }
  \pgfplotsinvokeforeach{5,6,7,8}{%
    \addplot[aimsTeal, line width=0.85pt, no marks] table[x=point, y expr=\thisrow{b#1}-5.612360]{data/si-bands.dat};
  }
  \addplot[dashed, gray!70, line width=0.6pt] coordinates {(0,0) (199,0)};
  \addplot[aimsAmber, only marks, mark=*, mark size=2.1pt] coordinates {(39,0) (73,0.610737)};
  \draw[-{Stealth[length=2mm]}, aimsAmber, line width=0.85pt] (axis cs:39,0.05) -- (axis cs:73,0.58);
  \node[anchor=west, font=\scriptsize, fill=white, fill opacity=0.9, text opacity=1, inner sep=2pt] at (axis cs:78,0.88) {\color{aimsAmber}$E_g = 0.611$~eV (indirect, PBE)};
  \node[anchor=west, font=\scriptsize, text=aimsNavy, fill=white, fill opacity=0.9, text opacity=1, inner sep=1.5pt] at (axis cs:84,-4.45) {Valence bands (1--4)};
  \node[anchor=west, font=\scriptsize, text=aimsTeal, fill=white, fill opacity=0.9, text opacity=1, inner sep=1.5pt] at (axis cs:4,4.85) {Conduction bands (5--8)};
\end{axis}
\end{tikzpicture}
\caption{PBE band structure of bulk silicon along the sampled $L$--$\Gamma$--$X$--$W$--$K$--$\Gamma$ path. Energies are referenced to the valence-band maximum at $\Gamma$. Orange markers indicate this maximum and the conduction-band minimum along $\Gamma$--$X$, which together define an indirect gap of 0.611~eV on the sampled path.}
\label{fig:si_bands}
\end{figure}

We checked the sampled $k$-points before assigning the band edges. On the $\Gamma$--$X$ segment, the endpoint recorded by VASP differed from the one listed in the archived path header. We therefore used the coordinates and eigenvalues from the solver output to plot the bands and locate their extrema (Figure~\ref{fig:si_bands}). The valence-band maximum lies at $\Gamma$, while the lowest sampled conduction-band state lies about 85\% of the way from $\Gamma$ to $X$. These states differ in energy by 0.611~eV and occur at distinct $k$-points, giving an indirect PBE band gap on the sampled path.

\subsection{Hydrogen Adsorption on Pt(111)}
\label{sec:catalysis}

We used AIMS-Matter to determine whether hydrogen adsorption at an fcc hollow site on Pt(111) is thermodynamically favorable at 0~V versus the reversible hydrogen electrode (RHE). The clean and H-covered surfaces shared the same four-layer $2\times2$ slab model, with the bottom two layers fixed. One H atom in the surface cell corresponds to a coverage of 0.25~monolayers.

AIMS-Matter combined the PBE total energies of the H-covered slab, the clean slab, and an isolated $\mathrm{H}_2$ molecule. Subtracting the clean-slab energy and half the molecular energy from the H-covered slab energy gives the adsorption energy per H atom. To estimate the adsorption free energy at room temperature, we used a literature value of $+0.24$~eV per H for the combined zero-point energy and entropy correction~\cite{norskov}.
\begin{align}
\Delta E_{\mathrm{H}^*} &= E(\mathrm{Pt(111)}+\mathrm{H}) - E(\mathrm{Pt(111)}) - \tfrac{1}{2} E(\mathrm{H}_2) = -0.47~\mathrm{eV}, \label{eq:pt_e} \\
\Delta G_{\mathrm{H}^*} &\simeq \Delta E_{\mathrm{H}^*} + \Delta E_{\mathrm{ZPE}} - T\Delta S = -0.47 + 0.24 = -0.23~\mathrm{eV} \label{eq:pt_g}
\end{align}

\begin{figure}[H]
\centering
\begin{tikzpicture}
\begin{axis}[
  name=ax1,
  width=0.65\linewidth,
  height=5.5cm,
  xmin=0.35, xmax=3.75,
  ymin=-0.49, ymax=0.16,
  xtick={1, 2, 3},
  xticklabels={$* + \mathrm{H}^+ + e^-$, $\mathrm{H}^*$, $* + \frac{1}{2}\mathrm{H}_2$},
  ylabel={Free energy $\Delta G$ (eV)},
  ymajorgrids,
  grid style={gray!22},
  tick label style={font=\footnotesize},
  label style={font=\small},
  title style={font=\small\bfseries},
  axis line style={aimsSlate}
]
  \addplot[dashed, gray!70, line width=0.65pt] coordinates {(0.35,0) (3.75,0)};
  \addplot[aimsTeal, line width=2.4pt] coordinates {(0.72,0) (1.28,0)};
  \addplot[aimsTeal, line width=2.4pt] coordinates {(1.72,-0.23) (2.28,-0.23)};
  \addplot[aimsTeal, line width=2.4pt] coordinates {(2.72,0) (3.28,0)};
  \addplot[dotted, aimsSlate, line width=0.9pt] coordinates {(1.28,0) (1.72,-0.23)};
  \addplot[dotted, aimsSlate, line width=0.9pt] coordinates {(2.28,-0.23) (2.72,0)};
  \draw[{Stealth[length=1.8mm]}-{Stealth[length=1.8mm]}, aimsAmber, line width=0.85pt] (axis cs:2.0,-0.01) -- (axis cs:2.0,-0.22);
  \node[anchor=north, font=\scriptsize, text=aimsAmber, fill=white, fill opacity=0.92, text opacity=1, inner sep=1.2pt] at (axis cs:2.0,-0.25) {$\Delta G(\mathrm{H}^*) = -0.23$~eV};
  \node[anchor=south, font=\scriptsize, text=aimsSlate] at (axis cs:2.0,0.025) {Reference ($\Delta G = 0$)};
  \node[anchor=south, font=\scriptsize, fill=aimsGrayLight, draw=aimsBorder, rounded corners=2pt, inner sep=2.5pt] at (axis cs:2.05,-0.465) {%
    $\Delta E_{\mathrm{H}^*} = -0.47$~eV $\;\cdot\;$ $\Delta E_{\mathrm{ZPE}} - T\Delta S = +0.24$~eV
  };
\end{axis}
\end{tikzpicture}
\caption{Hydrogen adsorption at the fcc hollow site on Pt(111) at 0.25~monolayers and $U=0$~V versus RHE. The clean surface ($*$) and half a gas-phase hydrogen molecule define the free-energy reference.}
\label{fig:pt_adsorption}
\end{figure}
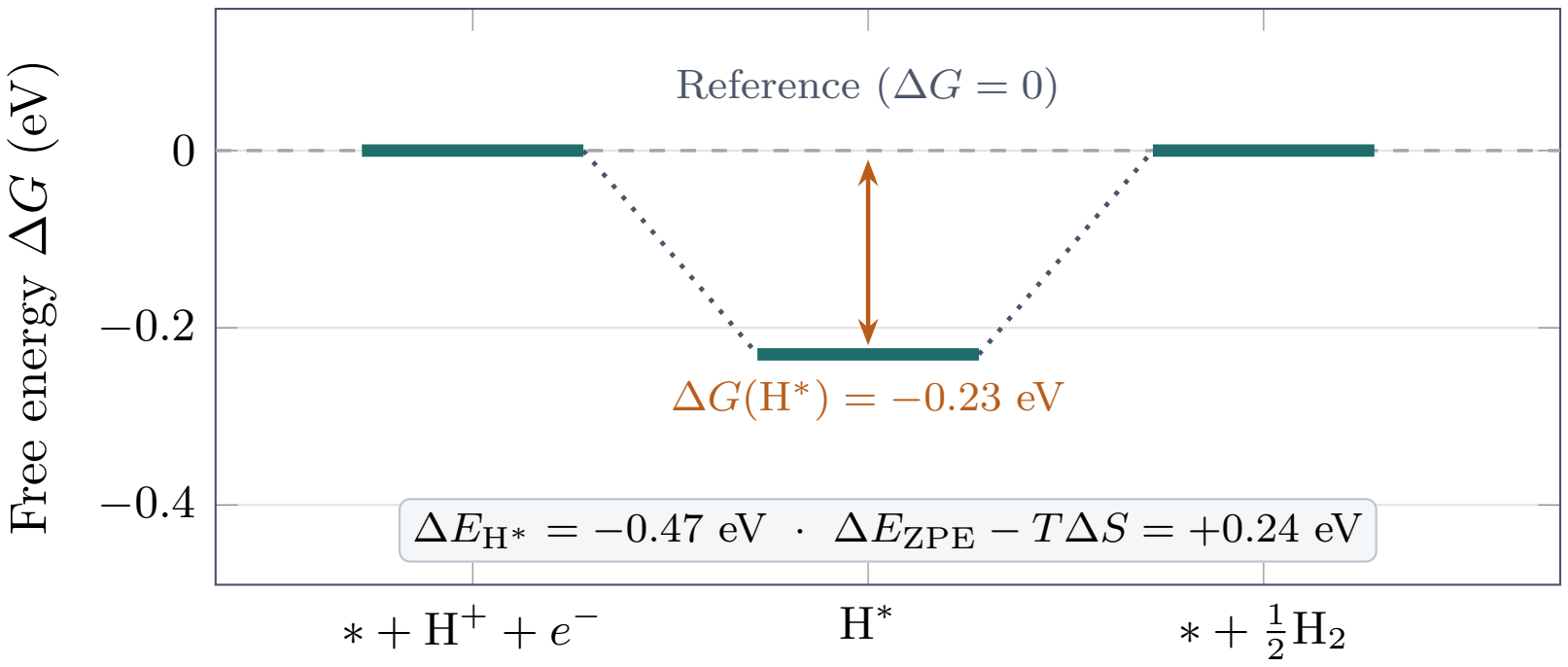

As Figure~\ref{fig:pt_adsorption} shows, the correction reduces the magnitude of the adsorption energy but preserves its sign. At the modeled coverage and potential, the adsorbed state lies 0.23~eV per H below the clean surface plus half a gas-phase $\mathrm{H}_2$ molecule, so adsorption at the fcc hollow site is thermodynamically favorable.

\subsection{Lattice Dynamics in Silicon}
\label{sec:phonons}

\begin{figure}[H]
\centering
\begin{tikzpicture}
\begin{axis}[
  name=pax1,
  width=0.43\linewidth,
  height=5.0cm,
  xmin=0, xmax=1000,
  ymin=0, ymax=105,
  xlabel={Temperature $T$ (K)},
  ylabel={$C_V$, $S$ (J\,K$^{-1}$\,mol$^{-1}$)},
  title={(a)},
  xmajorgrids, ymajorgrids,
  grid style={gray!22},
  xtick={0, 200, 400, 600, 800, 1000},
  xticklabel style={/pgf/number format/1000 sep={}},
  tick label style={font=\footnotesize},
  label style={font=\small},
  title style={font=\small\bfseries},
  legend pos=north west,
  legend style={font=\scriptsize, draw=aimsBorder, fill=white, fill opacity=0.92},
  axis line style={aimsSlate}
]
  \addplot[aimsTeal, line width=1.4pt, no marks] table[x=T, y=Cv]{data/si-phonon-thermal.dat};
  \addlegendentry{$C_V$ (2-atom cell)}
  \addplot[aimsNavy, line width=1.4pt, dashed, no marks] table[x=T, y=S]{data/si-phonon-thermal.dat};
  \addlegendentry{Entropy $S$}
  \addplot[aimsAmber, dotted, line width=0.95pt] coordinates {(0,49.887) (1000,49.887)};
  \addlegendentry{Dulong--Petit ($6R$)}
  \node[anchor=south east, font=\scriptsize, fill=aimsGrayLight, draw=aimsBorder, rounded corners=2pt, inner sep=2.5pt, align=left] at (axis cs:975,6) {%
    ZPE $= 11.68$~kJ/mol\\[-1pt]
    Imag.\ modes $= 0$\\[-1pt]
    $\Gamma$ residual $< 10^{-6}$~THz
  };
\end{axis}

\begin{axis}[
  name=pax2,
  at={(pax1.east)}, anchor=west, xshift=1.95cm,
  width=0.43\linewidth,
  height=5.0cm,
  xmin=3, xmax=29.5,
  ymin=55, ymax=150,
  xtick={5, 7, 9, 11, 15, 19, 23, 27},
  xticklabels={$5^3$, $7^3$, $9^3$, $11^3$, $15^3$, $19^3$, $23^3$, $27^3$},
  xlabel={Sampling $q$-mesh ($N \times N \times N$)},
  ylabel={$\kappa_{\mathrm{LBTE}}$ (300~K, W\,m$^{-1}$\,K$^{-1}$)},
  title={(b)},
  xmajorgrids, ymajorgrids,
  grid style={gray!22},
  tick label style={font=\footnotesize},
  label style={font=\small},
  title style={font=\small\bfseries},
  axis line style={aimsSlate}
]
  \fill[aimsTealLight, opacity=0.85] (axis cs:14.0,55) rectangle (axis cs:24.2,150);
  \node[anchor=north, font=\scriptsize, text=aimsTeal, align=center] at (axis cs:19.1,147) {Converged ($r_{\mathrm{tol}} = 5\%$)};

  \draw[dashed, aimsRed, line width=0.85pt] (axis cs:27,55) -- (axis cs:27,150);
  \node[anchor=east, font=\scriptsize, text=aimsRed, fill=white, fill opacity=0.92, text opacity=1, inner sep=1.5pt, align=right] at (axis cs:26.4,86) {TIMEOUT\\[-1pt]excluded};

  \addplot[aimsNavy, line width=1.4pt, mark=*, mark size=2.2pt, mark options={fill=aimsTeal}] table[x=n, y=kappa]{data/si-lbte-mesh.dat};
  \node[anchor=north, font=\scriptsize, text=aimsNavy] at (axis cs:22.4,126.5) {131.4};
  \node[anchor=west, font=\scriptsize, text=aimsNavy] at (axis cs:5.8,63.5) {64.1};
\end{axis}
\end{tikzpicture}
\caption{(a) Heat capacity and entropy from the VASP--\texttt{phonopy} calculation, per mole of two-atom Si cells. (b) Room-temperature lattice thermal conductivity from \texttt{phono3py} using its Si-PBEsol reference forces, plotted against the $q$-mesh density.}
\label{fig:phonon}
\end{figure}
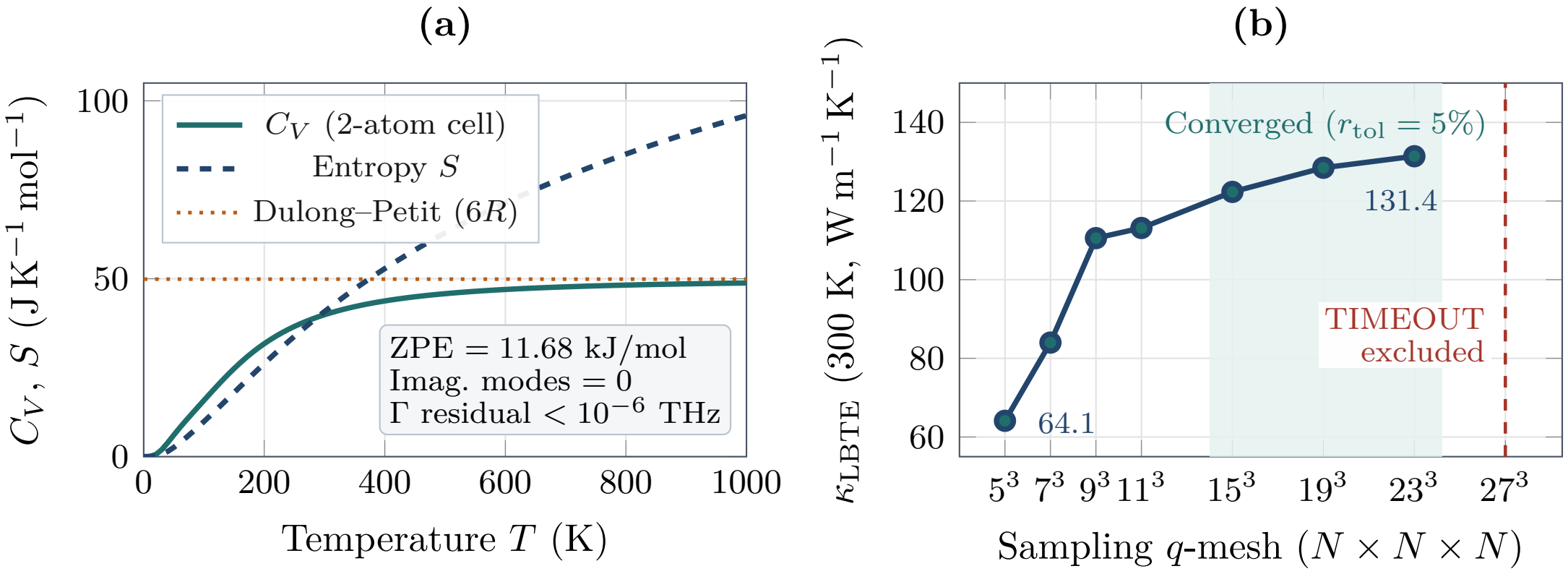

We used silicon to examine how its lattice heat capacity changes with temperature and how finely the phonon wave vectors must be sampled to estimate its room-temperature lattice thermal conductivity. For the heat capacity calculation, AIMS-Matter generated a displaced 16-atom supercell and used VASP to calculate the atomic forces. From these forces, \texttt{phonopy} obtained the harmonic force constants and phonon frequencies used to calculate the constant-volume heat capacity $C_V$ and vibrational entropy (Figure~\ref{fig:phonon}a). At 1000~K, $C_V$ reaches 48.81~J\,mol$^{-1}$\,K$^{-1}$ per mole of two-atom primitive cells, about 98\% of the corresponding Dulong--Petit limit of $6R$.

For thermal transport, we used a separate set of Si-PBEsol reference forces distributed with \texttt{phono3py}~\cite{phono3py}. The second-order force constants describe harmonic vibrations, while the third-order constants enter the calculation of three-phonon scattering. AIMS-Matter converted both sets of constants to \texttt{ShengBTE} format~\cite{shengbte} and checked the converted entries against the originals. To assess sensitivity to the $q$-point mesh, we used \texttt{phono3py} to solve the linearized phonon Boltzmann equation at 300~K (Figure~\ref{fig:phonon}b).

The calculated lattice thermal conductivity increased from 64.1~W\,m$^{-1}$\,K$^{-1}$ on the $5^3$ mesh to 128.5 on the $19^3$ mesh and 131.4 on the $23^3$ mesh. The last refinement changed the result by 2.3\%, within the chosen 5\% tolerance. The $27^3$ calculation reached its time limit, so $23^3$ was the finest mesh for which a conductivity was obtained.

\section{Discussion}
\label{sec:discussion}

In all three examples in Section~\ref{sec:demos}, interpreting the result required information from more than one calculation. For the silicon band structure, the fixed-density run used the relaxed geometry and the charge density from the self-consistent run. For hydrogen adsorption on Pt(111), the energy of the H-covered slab acquired meaning only in relation to the clean slab and the molecular hydrogen reference. For silicon thermal transport, comparing successive $q$-meshes showed how sensitive the calculated conductivity was to phonon sampling.

AIMS-Matter coordinates these steps through a division of work between the language model and the computational tools. The model plans the sequence from the researcher's request. The tools carry structures and charge densities between runs, combine energies, or extract the results needed for a convergence check. Because the inputs and solver outputs remain available for inspection, researchers can trace a reported value back to the calculations from which it was obtained.

Inspecting these records also helps researchers decide whether a workflow check reflects the physical model. In a MnO(100) slab calculation, for example, we found that the convergence check included forces on atoms held fixed during relaxation. We revised the tool to test only force components along unconstrained directions. The examples presented here demonstrate individual workflows. Establishing how often the agent completes such workflows successfully across different materials will require a broader evaluation.

\section{Conclusion}
\label{sec:conclusion}

AIMS-Matter provides a natural-language interface to first-principles calculations for studies of catalysis, defects, and lattice dynamics. Researchers can ask the agent to handle one step or the full process of the calculation. In addition, the agent prepares input files, monitors jobs, and passes results between steps, reducing repetitive manual work throughout the workflow. We envision AIMS-Matter as infrastructure for materials research based on first-principles calculations.

\section*{Acknowledgements}

This work was supported by the Yunnan Provincial Science and Technology United Graduate School (Grant No.\ 202402AO370001), the National Natural Science Foundation of China (Grant Nos.\ 12474235 and 22576107), and the Key Program of Tianjin Natural Science Foundation (Grant No.\ 24JCZDJC01230).


\end{document}